\documentclass[10pt,final]{ieeeconf}
\usepackage{bm}
\usepackage{booktabs,multirow,graphicx}
\usepackage{amsmath,amssymb}
\usepackage[capitalize,nameinlink]{cleveref}
\crefname{equation}{}{}
\Crefname{equation}{Equation}{Equations}
\newcommand{\RR}{\mathbb{R}}
\newcommand{\hsa}{H$^2$SA-Net}
\newcommand{\pmv}[2]{\ensuremath{#1\,{\pm}\,#2}}
\newcommand{\pmvb}[2]{\textbf{#1}\,\ensuremath{\pm}\,\textbf{#2}}
\title{Beyond the Blue: Learning a Shared Underwater Prior for Semantic Segmentation}
\addauthor{Yibo Zhang}{1}
\addauthor{Haiquan Wang}{1}
\addauthor{Hanyang Xia}{1}
\addauthor{Jingwen Zhao}{2}
\addauthor{Fan Zhou}{1,*}
\addaffiliation{1}{Beihang University, Beijing, China}
\addaffiliationbreak{2}{Shanghai University of Engineering Science, Shanghai, China}
\firstcolumnfootnote{Yibo Zhang: \texttt{zhangyib@buaa.edu.cn}.}
\firstcolumnfootnote{\textsuperscript{*}Corresponding author: Fan Zhou (\texttt{fanzhou@buaa.edu.cn}).}
\makeatletter
\newcommand{\ps@preprint}{%
  \let\@oddhead\@empty\let\@evenhead\@empty
  \def\@oddfoot{\parbox{\textwidth}{\centering\normalfont\footnotesize
    This work has been submitted to the IEEE for possible publication.\\ Copyright may be transferred without notice, after which this version may no longer be accessible.}}
  \let\@evenfoot\@oddfoot}
\makeatother
\begin{document}
\maketitle
\thispagestyle{preprint}

\begin{abstract}
Color casts and reduced local contrast in underwater images obscure object boundaries, making accurate semantic segmentation challenging.
In encoder--decoder networks, subtle color and contrast cues may diminish during downsampling, limiting their availability across decoder scales.
We propose AquaPrior, which learns a shared, full-resolution underwater prior from global color statistics and local contrast using only segmentation masks for supervision.
Computed once from the input image, the prior guides local depthwise filtering and entropy-routed self-attention across four decoder stages to refine spatial details and aggregate global context.
On SUIM, adding AquaPrior improves the mean intersection over union (mIoU) and boundary F1 (BF1) of \hsa{} by 5.04 and 7.14 percentage points, respectively, and improves BF1 by 3.88 points on semantic masks derived from USIS10K.
Across four backbones---including UWT-Net (64.92\% mIoU at 62~FPS with 0.66\% extra parameters) and an ImageNet-pretrained ResNet-50 U-Net (66.67\% mIoU)---AquaPrior consistently improves both region and boundary accuracy.
\end{abstract}

\section{Introduction}
\label{sec:intro}
A diver's fin may be easy to recognize in turbid water even when its outline is difficult to trace.
In underwater semantic segmentation~\cite{islam2020suim,sauder2025coralscapes}, a mask can cover most of an object while missing fine details along its boundary.
On SUIM (\Cref{tab:main}), \hsa{}~\cite{h2sanet2026} outperforms UWT-Net~\cite{zhang2025uwtnet} in mean intersection over union (mIoU) but trails it in boundary F1 (BF1).

Wavelength-dependent attenuation shifts the balance among RGB channels, while backscatter reduces local contrast~\cite{akkaynak2018revised,akkaynak2019seathru}.
Image enhancement methods correct color casts~\cite{islam2020funiegan,li2020uieb}, and task-driven approaches use semantic constraints or perceptual losses to preserve details relevant to recognition~\cite{yu2025taskdriven,lin2026downstreamuie}.
UWSegFormer~\cite{uwsegformer} weights features by image quality and aggregates them across scales, while PAPNet~\cite{zhou2026papnet} uses an imaging model to guide RGB--depth fusion.
We focus on how an RGB-only decoder can retain access to weak color and contrast cues as it refines a mask.

Consider the faint color transition between the fin and the surrounding water.
A coarse decoder stage could use this cue to separate the diver from the background, while a finer stage could use it to trace the fin's outline.
In U-Net~\cite{ronneberger2015unet}, however, each skip connection draws from a different encoder layer.
A transition visible in shallow features may weaken as the encoder downsamples them.
Can we extract these cues once at full resolution and let each decoder stage learn how to use them?

We propose \textbf{AquaPrior}, which uses global channel statistics to calibrate the input RGB image and measures local contrast relative to a neighborhood mean.
A lightweight network encodes the calibrated image and its local contrast into a single full-resolution feature map, the \emph{shared underwater prior}.
Each of four decoder stages pools this map to its own resolution and applies a stage-specific projection before combining it with the decoder features.
Both local filtering and global attention operate on these fused features.

Our main contributions are threefold.
\begin{itemize}
\item We learn a 16-channel underwater prior using only segmentation masks for supervision. Sharing this map gives each decoder stage direct access to color and contrast cues extracted at full resolution.
\item We introduce prior-guided dual-path refinement (PGDR), which combines depthwise filtering at each stage's native resolution with self-attention on pooled features. The attention path assigns greater weight to heads with lower attention entropy.
\item We evaluate AquaPrior on SUIM and a semantic projection of USIS10K over three random runs across from-scratch and ImageNet-pretrained backbones. On SUIM, AquaPrior improves mIoU/BF1 by 5.04/7.14\,pp on \hsa{}, 6.90/7.52\,pp on UWT-Net, and 1.49/0.41\,pp on a pretrained ResNet-50 U-Net.
\end{itemize}

\section{Related work}
\label{sec:related}
\subsection{Underwater segmentation and enhancement}

Underwater semantic segmentation is challenged by color casts and contrast loss caused by wavelength-dependent attenuation and backscatter~\cite{akkaynak2018revised,akkaynak2019seathru}.
SUIM~\cite{islam2020suim} and Coralscapes~\cite{sauder2025coralscapes} provide dense annotations for underwater scene parsing, while USIS10K~\cite{lian2024usis10k} focuses on salient instance segmentation.
SUIM-Net~\cite{islam2020suim} employs residual skip blocks for efficient underwater segmentation, and WaterSNet~\cite{chen2022watersnet} combines random style adaptation with a Siamese network.

To mitigate underwater degradation, image enhancement methods aim to restore color balance and visual clarity~\cite{islam2020funiegan,li2020uieb}, while task-driven approaches use semantic constraints or perceptual losses to aid recognition~\cite{yu2025taskdriven,lin2026downstreamuie}.
UWSegFormer~\cite{uwsegformer} combines image quality attention with multi-scale feature aggregation and introduces an edge learning loss to improve boundary prediction.
PAPNet~\cite{zhou2026papnet} uses physics-guided RGB--depth fusion with a frozen SAM~2~\cite{ravi2025sam2} backbone and samples point prompts from pixel labels during training.

AquaPrior learns a full-resolution prior that combines global color statistics with local contrast from RGB images.
Supervised solely by segmentation masks, this prior is shared across decoder stages, giving each stage direct access to underwater visual cues extracted at the original image resolution.

\subsection{Multi-scale decoding and boundary guidance}

Encoder--decoder networks commonly combine features at different resolutions to recover spatial details.
U-Net~\cite{ronneberger2015unet} transfers shallow encoder features to corresponding decoder stages through skip connections.
KM-UNet~\cite{zhang2026kmunet} combines selective-scan Mamba with Kolmogorov--Arnold networks to capture global and local features.
UWT-Net~\cite{zhang2025uwtnet} models frequency information through wavelet convolutions, while \hsa{}~\cite{h2sanet2026} incorporates hyperbolic self-attention into a wavelet backbone to capture hierarchical feature relationships.

Boundary-guided methods further introduce explicit edge information into the decoding process.
ET-Net~\cite{zhang2019etnet} learns edge-attention representations from shallow encoder features and propagates them to multiple decoder scales.
MEGANet~\cite{bui2024meganet} extracts Laplacian high-frequency features from the input image and uses them to guide attention at multiple resolutions.

In underwater images, both color imbalance and contrast loss can affect the visibility of local boundaries.
AquaPrior jointly encodes calibrated RGB information and local contrast into a learned shared prior.
Each decoder stage adapts this prior through a stage-specific projection and uses the fused features for local filtering and global context modeling.
Operating on Euclidean feature maps, AquaPrior can be integrated into \hsa{} without modifying its hyperbolic operations and can also be applied to Euclidean backbones.

\begin{figure*}[t]
\centering
\includegraphics[width=0.96\textwidth]{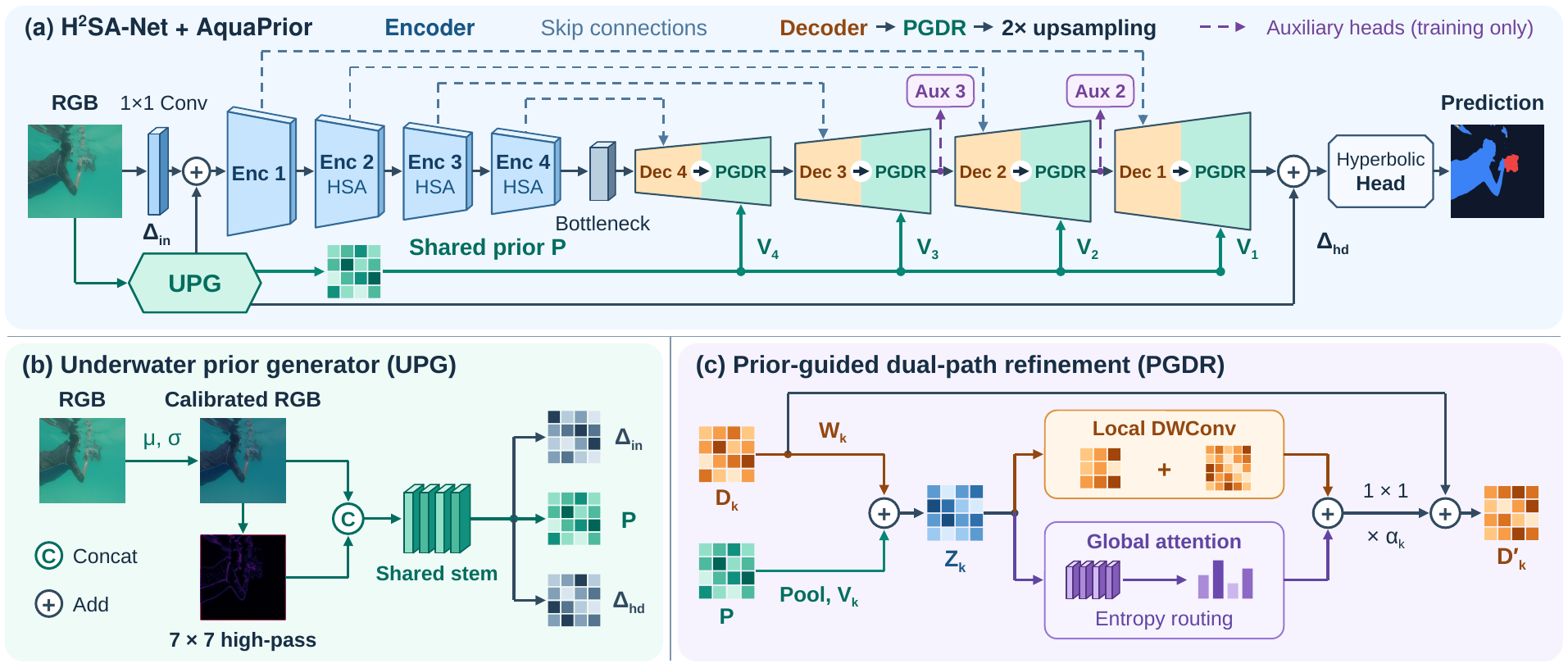}
\caption{\hsa{} + AquaPrior. (a) At each stage, PGDR (green) refines the decoder output (orange) before $2\times$ upsampling. Blue dashed arrows show skip connections. Purple arrows lead to training-only auxiliary heads. (b) The UPG generates a shared prior $\mathbf P$ and two residuals. (c) PGDR fuses projected decoder and prior features for parallel local filtering and entropy-routed attention. Grids and head weights are schematic.}
\label{fig:arch}
\end{figure*}

\section{Proposed method}
\label{sec:method}

AquaPrior computes a full-resolution prior once per RGB image $\mathbf I\in[0,1]^{3\times256\times256}$ (\Cref{fig:arch}).
Each of four decoder stages adapts the same color and contrast cues to guide local filtering and global attention.

Our \hsa{} implementation predicts eight logits per pixel.
A $1\times1$ convolution maps $\mathbf I$ to 64 channels.
The encoder produces $(128,256,512,1024)$ channels at resolutions $(128^2,64^2,32^2,16^2)$, respectively.
Stages 2--4 apply hyperbolic self-attention and project back to Euclidean space.
The backbone and Poincar\'e head share learnable curvature $c=\mathrm{softplus}(c_{\rm raw})+10^{-5}$.

\subsection{Underwater prior generator (UPG)}
\label{sec:prior}

\textbf{Color calibration.}
We compute per-image channel means $\bm\mu$ and standard deviations $\bm\sigma$, adding $10^{-5}$ to the variance before taking the square root.
An MLP ($6\to16\to6$ with SiLU) maps $[\bm\mu,\bm\sigma]$ to $\mathbf u\in\RR^6$ for a bounded channelwise transform
\begin{equation}
\label{eq:calib}
\begin{aligned}
\mathbf s &= 1+0.25\tanh(\mathbf u_{1:3}),\quad
\mathbf b=0.15\tanh(\mathbf u_{4:6}),\\
\widetilde{\mathbf I} &= \mathbf s\odot\mathbf I+\mathbf b .
\end{aligned}
\end{equation}

\textbf{Local contrast.}
Average pooling with unit stride and three pixels of zero padding gives the local mean. The signed residual is
\begin{equation}
\label{eq:hf}
\mathbf I_{\rm hf}=\widetilde{\mathbf I}
-\mathrm{AvgPool}_{7\times7}(\widetilde{\mathbf I}).
\end{equation}
Where the window excludes padding, $\mathbf b$ cancels and $\mathbf s$ rescales the signed contrast.

\textbf{Prior and residuals.}
We encode the concatenation $[\widetilde{\mathbf I},\mathbf I_{\rm hf}]$ into a 32-channel map $\mathbf F$ using a $3\times3$ convolution followed by a $3\times3$ depthwise convolution, each with batch normalization (BN) and SiLU.
Three $1\times1$ projections yield
\begin{equation}
\label{eq:prior_out}
\begin{aligned}
\mathbf P &= \mathrm{SiLU}(\mathrm{BN}(W_p(\mathbf F))),\\
\Delta_{\rm in} &= \gamma_{\rm in}W_{\rm in}(\mathbf F),\quad
\Delta_{\rm hd} = \gamma_{\rm hd}W_{\rm hd}(\mathbf F).
\end{aligned}
\end{equation}
All stages share $\mathbf P\in\RR^{16\times256\times256}$.
We add $\Delta_{\rm in}$ after the input convolution and $\Delta_{\rm hd}$ before classification.
Both learnable residual gains start at $10^{-2}$.

\subsection{Prior-guided dual-path refinement (PGDR)}
\label{sec:decoder}

\textbf{Stage-specific fusion.}
For decoder features $\mathbf D_k\in\RR^{C_k\times r_k\times r_k}$ at $k=4,3,2,1$, the pairs $(C_k,r_k)$ are $(512,16)$, $(256,32)$, $(128,64)$ and $(64,128)$, respectively.
At each stage we pool $\mathbf P$ to $r_k\times r_k$ and sum two 64-channel projections to obtain
\begin{equation}
\label{eq:fusion}
\mathbf Z_k=W_k(\mathbf D_k)
+V_k\big(\mathrm{Pool}_{r_k}(\mathbf P)\big).
\end{equation}
The four stage-specific, bias-free $1\times1$ projections $V_k$ use $4{,}096$ weights in total.

\textbf{Local filtering.}
Parallel depthwise filters at the native stage resolution yield
\begin{equation}
\label{eq:local}
\mathbf Y_{\rm loc}=\mathrm{DWConv}_{3\times3}(\mathbf Z_k)
+\mathrm{DWConv}_{5\times5}(\mathbf Z_k).
\end{equation}

\textbf{Entropy-routed attention.}
To limit computation, we adaptively pool $\mathbf Z_k$ to side length $\min(r_k,32)$, flatten it into $N\leq1{,}024$ tokens and apply LayerNorm.
Each of four 16-dimensional heads computes
$\mathbf A_h=\mathrm{softmax}_{\rm row}(\mathbf Q_h\mathbf K_h^\top/4)$
and $\mathbf O_h=\mathbf A_h\mathbf V_h^{\rm att}$.
The mean row entropy of $\mathbf A_h$ is
\begin{equation}
\label{eq:entropy}
H_h=-\frac{1}{N}\sum_{i=1}^N\sum_{j=1}^N
A_{h,ij}\log\big(\max(A_{h,ij},10^{-8})\big).
\end{equation}
Weights $w_h=4\,\mathrm{softmax}_h(-H_h)$ favor heads with more concentrated attention and average to one.
We concatenate the weighted outputs and resize to $r_k\times r_k$ to obtain
\begin{equation}
\label{eq:glb_agg}
\mathbf Y_{\rm glb}=\mathrm{Up}_{r_k}\big(
\mathrm{Reshape}([w_1\mathbf O_1,\ldots,w_4\mathbf O_4])\big).
\end{equation}

\textbf{Residual update.}
A $1\times1$ projection back to $C_k$ channels gives the residual update
\begin{equation}
\label{eq:stage_out}
\mathbf D'_k=\mathbf D_k+
\alpha_k W_k^{\rm out}(\mathbf Y_{\rm loc}+\mathbf Y_{\rm glb}).
\end{equation}
We initialize $\alpha_k$ to $10^{-3}$. Each stage upsamples $\mathbf D'_k$ by $2\times$ with LeakyReLU.
On UWT-Net, SegFormer-B2 and ResNet-50 U-Net, the same UPG guides one PGDR block at each of four scales.

\subsection{Training objective}
\label{sec:loss}

For deep supervision~\cite{lee2015deepsup}, two training-only Euclidean heads ($3\times3$ Conv--BN--SiLU--$1\times1$ Conv) predict $\hat Y_3$ and $\hat Y_2$ from $\mathbf D'_3$ and $\mathbf D'_2$, respectively.
With main prediction $\hat Y$ and mask $Y$, the loss at $256\times256$ is
\begin{equation}
\label{eq:loss}
\mathcal L=\ell(\hat Y,Y)+0.2\ell(\hat Y_3,Y)+0.2\ell(\hat Y_2,Y).
\end{equation}
Each $\ell$ combines class-weighted cross-entropy with $0.5$ times the macro soft Dice loss~\cite{milletari2016vnet}.
For class frequency $f_c$ and mean frequency $\bar f$, we clip $\sqrt{\bar f/f_c}$ to $[0.25,4]$ and normalize weights to unit mean.
Both losses ignore label 255.

\begin{table*}[t]
\centering
\caption{Comparison with state-of-the-art segmentation models on SUIM and the semantic projection of USIS10K. Results (\%) are reported as the mean and standard deviation over three random runs. Bold and underlined values indicate the best and second-best results, respectively.}
\label{tab:main}
\setlength{\tabcolsep}{6.2pt}
\renewcommand{\arraystretch}{1.04}
\begin{tabular}{lcccccc}
\toprule
\multirow{2}{*}{\textbf{Method}} & \multicolumn{3}{c}{\textbf{SUIM (110 test images)}} & \multicolumn{3}{c}{\textbf{USIS10K semantic projection (1,596 test images)}} \\
\cmidrule(lr){2-4}\cmidrule(lr){5-7}
 & mIoU $\uparrow$ & Macro Dice $\uparrow$ & BF1-2px $\uparrow$ & mIoU $\uparrow$ & Macro Dice $\uparrow$ & BF1-2px $\uparrow$ \\
\midrule
SegFormer-B2~\cite{xie2021segformer} & \pmv{46.70}{3.13} & \pmv{60.84}{3.32} & \pmv{35.74}{2.49} & \pmv{43.39}{1.29} & \pmv{56.57}{1.04} & \pmv{30.24}{1.74} \\
CNM-UNet~\cite{cnmunet2026} & \pmv{50.97}{2.02} & \pmv{63.40}{2.29} & \pmv{40.10}{1.78} & \pmv{46.48}{2.16} & \pmv{58.44}{2.54} & \pmv{37.87}{2.86} \\
DeepLabV3-R50~\cite{chen2017deeplabv3} & \pmv{52.21}{1.19} & \pmv{66.28}{1.33} & \pmv{40.74}{0.11} & \pmv{48.64}{0.33} & \pmv{61.09}{0.22} & \pmv{38.40}{0.93} \\
Mobile U-ViT-L~\cite{mobileuvit2025} & \pmv{55.16}{2.09} & \pmv{69.26}{1.93} & \pmv{44.83}{1.54} & \pmv{47.63}{0.28} & \pmv{60.41}{0.30} & \pmv{39.64}{0.92} \\
SUIM-Net (RSB)~\cite{islam2020suim} & \pmv{56.24}{0.66} & \pmv{70.47}{0.48} & \pmv{44.91}{0.48} & \pmv{40.38}{0.36} & \pmv{53.08}{0.42} & \pmv{31.57}{2.06} \\
\midrule
UWT-Net~\cite{zhang2025uwtnet} & \pmv{58.02}{1.03} & \pmv{70.88}{0.81} & \underline{\pmv{51.56}{1.60}} & \pmv{51.94}{0.15} & \pmv{63.55}{0.22} & \underline{\pmv{48.14}{1.13}} \\
\hsa{}~\cite{h2sanet2026} & \underline{\pmv{58.73}{0.96}} & \underline{\pmv{71.36}{0.64}} & \pmv{49.71}{1.46} & \underline{\pmv{52.32}{1.06}} & \underline{\pmv{64.01}{0.97}} & \pmv{47.76}{1.96} \\
\textbf{\hsa{} + AquaPrior} & \pmvb{63.77}{0.83} & \pmvb{74.74}{0.50} & \pmvb{56.84}{0.59} & \pmvb{52.72}{0.40} & \pmvb{64.47}{0.22} & \pmvb{51.64}{0.49} \\
\bottomrule
\end{tabular}
\end{table*}

\section{Experiments}
\label{sec:exp}

\subsection{Datasets and evaluation protocol}
\label{sec:setup}

\textbf{SUIM.}
On the 110 official test images~\cite{islam2020suim}, we evaluate all eight classes (water, diver, plant, wreck, robot, reef, fish and seafloor).
Of the 1,525 training and validation pairs, four match test images by SHA-256 hash.
After removing them, we group identical files by hash and reserve 20\% of groups for validation, leaving 1,219 training and 302 validation images.

\textbf{USIS10K.}
We convert salient instances to seven foreground classes plus background using the official split (7,442 training, 1,594 validation and 1,596 test images)~\cite{lian2024usis10k}.
At the original resolution, we merge same-class polygons and ignore cross-class overlaps (label 255, 0.027\% of test pixels after resizing).
Unannotated pixels count as background and account for 82.31\% of valid test pixels.

\textbf{Training.}
We train each of the eight models in \Cref{tab:main} three times per dataset (48 runs in total).
All runs start from scratch at $256\times256$ in FP32 with AMP and TF32 disabled and use the same geometric and underwater color-gain augmentations.
We use AdamW~\cite{loshchilov2019adamw} with batch size 8, weight decay $10^{-2}$, gradient clipping at 1.0 and cosine decay from $10^{-3}$ over at most 200 epochs.
Curvature parameters use one tenth of the base learning rate.
We select checkpoints by validation mIoU and stop after 30 epochs on SUIM or 40 on USIS10K without improvement (threshold $2\times10^{-4}$).

\textbf{Metrics.}
We compute mIoU and macro Dice from dataset-wide confusion matrices.
We adapt boundary F1~\cite{csurka2013bf1,cheng2021boundaryiou} to a two-pixel tolerance (BF1-2px) by matching inner contours from $3\times3$ erosion within a $5\times5$ window.
For repeated experiments, we report means over three random runs and compute population standard deviations (SDs).

\subsection{Region and boundary accuracy}
\label{sec:main_res}

\textbf{Main results.}
\hsa{} + AquaPrior achieves the highest mean scores in all six columns of \Cref{tab:main}.
On SUIM, mIoU rises from 58.73\% to 63.77\% and BF1 from 49.71\% to 56.84\%.
The mIoU gain ranges from 3.85 to 6.80 percentage points (pp) across runs.
\hsa{} + AquaPrior also exceeds UWT-Net, the strongest BF1 baseline, by 5.28\,pp.

On projected USIS10K, the gain over \hsa{} is larger for BF1 (3.88\,pp) than for mIoU (0.40\,pp).
BF1 improves in all three runs, by 6.29, 3.33 and 2.03\,pp, respectively.

\textbf{Paired image-level analysis.}
We average per-image differences over runs and bootstrap the 1,596 paired USIS10K test images ($B=2{,}000$).
Mean gains over \hsa{} are 1.22\,pp for mIoU (95\% CI $[0.89,1.57]$) and 6.17\,pp for BF1 (95\% CI $[5.65,6.70]$), with $p<0.001$ for both.
\hsa{} + AquaPrior improves mIoU on 71.4\% of images and BF1 on 78.8\%.
These intervals apply to per-image means conditional on the three training runs.

\begin{table}[t]
\centering
\caption{Per-class IoU (\%) on SUIM, averaged over three random runs.}
\label{tab:perclass_suim}
\setlength{\tabcolsep}{2.55pt}
\renewcommand{\arraystretch}{1.04}
\resizebox{\columnwidth}{!}{%
\begin{tabular}{lcccccccc}
\toprule
\textbf{Method} & Wat. & Div. & Pla. & Wre. & Rob. & Ree. & Fis. & Sea. \\
\midrule
SegFormer-B2 & 86.52 & 41.10 & 10.63 & 34.83 & 44.48 & 53.82 & 41.09 & 61.16 \\
CNM-UNet & 86.12 & 63.41 & 6.37 & 48.46 & 30.89 & 57.45 & 54.61 & 60.44 \\
DeepLabV3-R50 & 86.02 & 57.86 & 13.94 & 41.64 & 50.02 & 56.55 & 49.38 & 62.26 \\
Mobile U-ViT-L & 86.41 & 61.52 & 20.08 & 46.38 & 51.23 & 57.60 & 55.19 & 62.83 \\
SUIM-Net (RSB) & 86.03 & 63.33 & \textbf{24.34} & 44.50 & 58.28 & 59.43 & 53.07 & 60.94 \\
UWT-Net & 88.37 & 70.12 & 15.58 & 55.51 & 39.03 & 61.81 & 65.80 & \textbf{67.93} \\
\hsa{} & 88.87 & 72.68 & 12.92 & 54.28 & 50.46 & 61.03 & 62.44 & 67.18 \\
\textbf{\hsa{} + AquaPrior} & \textbf{90.21} & \textbf{78.74} & 8.58 & \textbf{62.97} & \textbf{69.34} & \textbf{63.77} & \textbf{69.05} & 67.53 \\
\bottomrule
\end{tabular}%
}
\end{table}

\begin{table}[t]
\centering
\caption{Per-class IoU (\%) on the semantic projection of USIS10K, averaged over three random runs.}
\label{tab:perclass_usis}
\setlength{\tabcolsep}{2.55pt}
\renewcommand{\arraystretch}{1.04}
\resizebox{\columnwidth}{!}{%
\begin{tabular}{lcccccccc}
\toprule
\textbf{Method} & BG & Div. & Pla. & Wre. & Rob. & Ree. & Fis. & Sea. \\
\midrule
SUIM-Net (RSB) & 86.98 & 56.45 & 10.83 & 34.23 & 34.10 & 35.58 & 57.19 & 7.70 \\
SegFormer-B2 & 87.73 & 53.14 & 8.51 & 42.28 & 50.69 & 38.96 & 53.67 & 12.17 \\
CNM-UNet & 89.43 & 65.40 & 6.74 & 45.71 & 50.07 & 39.06 & 65.95 & 9.48 \\
Mobile U-ViT-L & 89.49 & 64.87 & \textbf{12.19} & 42.01 & 54.68 & 42.27 & 63.57 & 11.99 \\
DeepLabV3-R50 & 89.09 & 64.66 & 9.63 & 54.56 & 55.98 & 39.00 & 63.87 & 12.36 \\
UWT-Net & 90.97 & 72.76 & 10.06 & \textbf{57.82} & \textbf{59.93} & 41.68 & 70.74 & 11.55 \\
\hsa{} & 91.03 & 73.14 & 11.10 & 57.45 & 59.78 & 43.18 & 70.95 & 11.90 \\
\textbf{\hsa{} + AquaPrior} & \textbf{91.71} & \textbf{74.73} & 11.04 & 56.57 & 58.06 & \textbf{43.19} & \textbf{72.20} & \textbf{14.23} \\
\bottomrule
\end{tabular}%
}
\end{table}

\textbf{Class-wise results.}
Relative to \hsa{}, IoU increases for seven of eight SUIM classes and five of eight projected USIS10K classes (\Cref{tab:perclass_suim,tab:perclass_usis}).
On SUIM, robot IoU rises from 50.46\% to 69.34\%, accounting for 2.36\,pp of the 5.04\,pp mIoU gain.
The remaining seven classes gain 3.06\,pp on average, although plant IoU falls from 12.92\% to 8.58\%.
Confusion analysis shows that 63.9\% of ground-truth plant pixels (3.6\% of test pixels) are absorbed by the prevalent reef class (18.9\%), even as plant precision rises from 44.0\% to 51.8\%.

\textbf{Image subsets.}
We use separate median splits for RMS luminance contrast and RGB channel spread $\max_{c,c'}|\mu_c-\mu_{c'}|$.
Relative to \hsa{}, SUIM mIoU improves by 6.90\,pp in the low-contrast half (59.63\% to 66.53\%) and 1.70\,pp in the high-contrast half (50.73\% to 52.43\%), with 55 images each.
Class composition may also affect this gap.
On projected USIS10K, BF1 improves by 4.59\,pp for small foregrounds ($n=798$) and 3.90\,pp for high channel spread.

\begin{figure*}[t]
\centering
\includegraphics[width=0.84\textwidth]{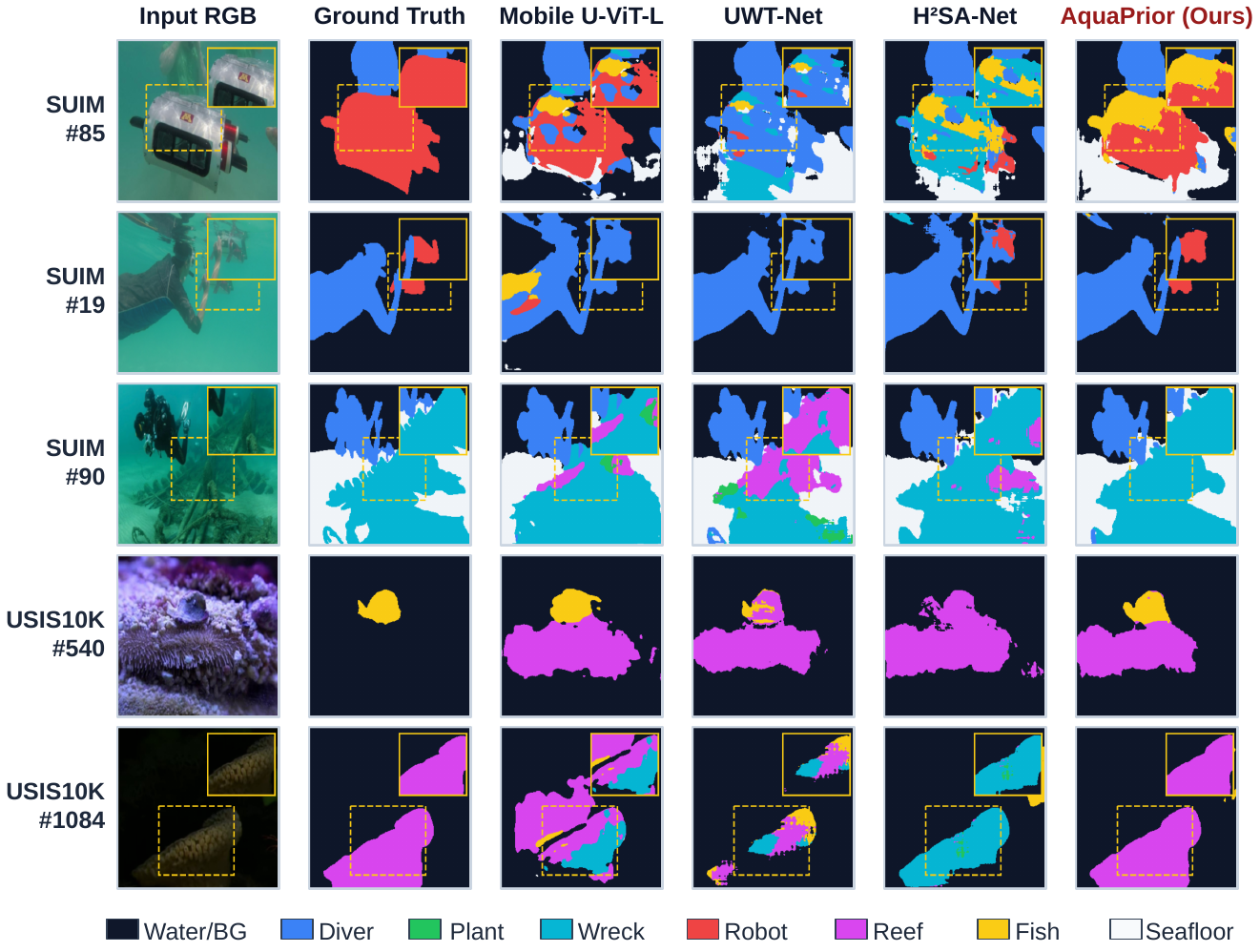}
\caption{Predictions on SUIM (top three rows) and projected USIS10K (bottom two), where AquaPrior (Ours) denotes \hsa{} + AquaPrior. Insets enlarge selected boundaries. In row four (\#540), the mask labels the fish but omits the adjacent reef. Predictions of the reef count as false positives.}
\label{fig:qual}
\end{figure*}

\begin{figure}[t]
\centering
\includegraphics[width=0.85\columnwidth]{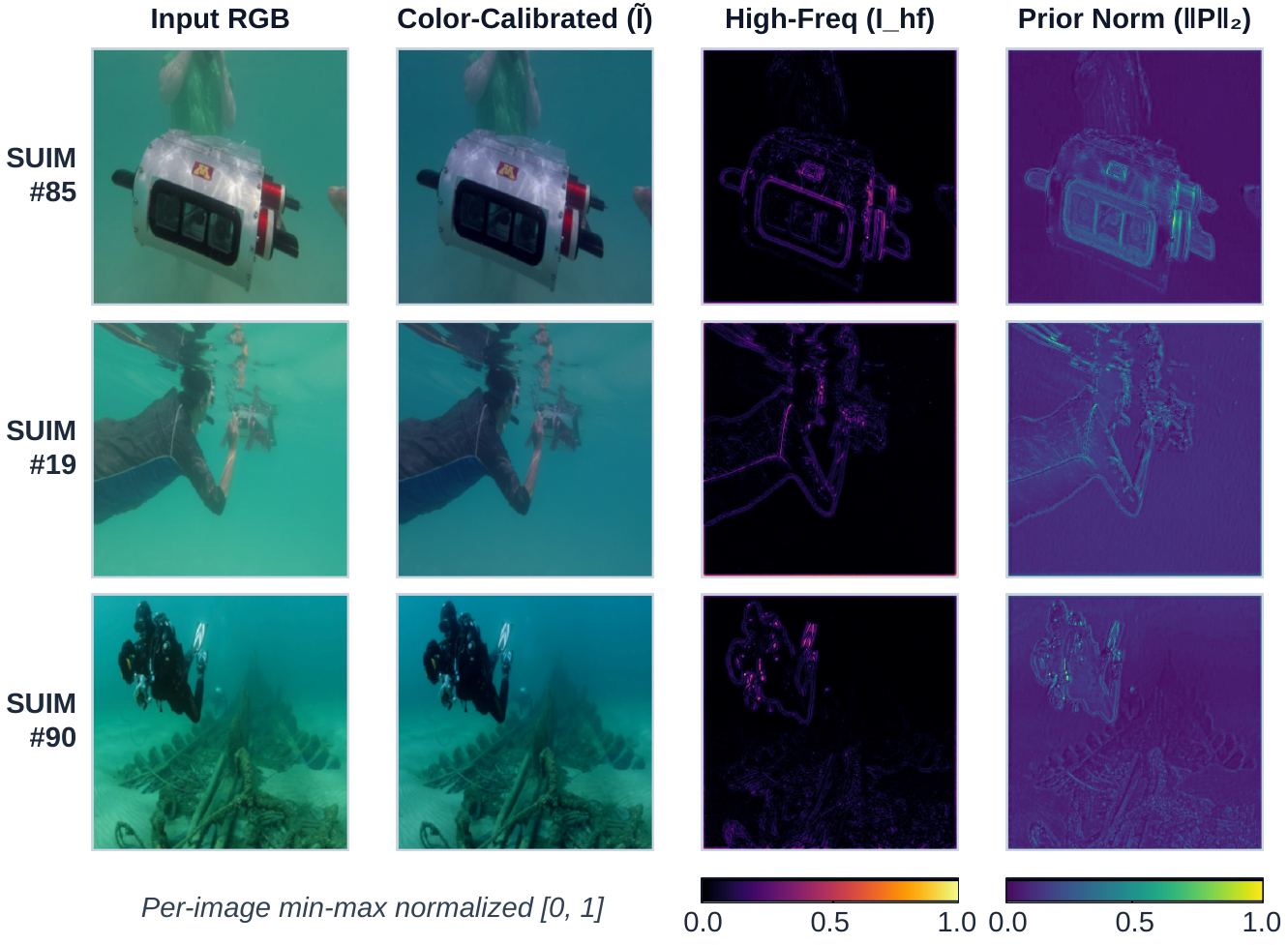}
\caption{SUIM inputs, calibrated images $\widetilde{\mathbf I}$, local contrast $\mathbf I_{\rm hf}$ and prior norms $\|\mathbf P\|_2$. Each heat map is independently scaled to $[0,1]$.}
\label{fig:prior}
\end{figure}

\textbf{Qualitative results.}
In \Cref{fig:qual}, \hsa{} + AquaPrior separates the robot from the diver in SUIM~\#19 and reduces wreck--reef confusion in \#90.
On USIS10K~\#1084, its reef prediction follows the annotated contour more closely than either wavelet baseline.
In \Cref{fig:prior}, both local contrast and prior norm highlight parts of object contours, including the robot outline.

\subsection{Cross-backbone evaluation and inference cost}
\label{sec:eff}

\begin{table}[t]
\centering
\caption{Performance on SUIM before and after adding AquaPrior. Scores (\%) are means over three random runs. For augmented models, we also report SDs, parameters (M) and FP32 throughput on an RTX~3090. $^\dagger$ImageNet-1K pretrained encoder fine-tuned with $\mathrm{lr}=3\times10^{-4}$.}
\label{tab:transfer}
\setlength{\tabcolsep}{3pt}
\renewcommand{\arraystretch}{1.06}
\resizebox{\columnwidth}{!}{%
\begin{tabular}{@{}lcccccc@{}}
\toprule
& \multicolumn{2}{c}{Base} & \multicolumn{4}{c}{With AquaPrior} \\
\cmidrule(lr){2-3}\cmidrule(lr){4-7}
Backbone & mIoU & BF1 & mIoU & BF1 & M & FPS \\
\midrule
SegFormer-B2 & 46.70 & 35.74 & \pmv{49.71}{1.47} & \pmv{38.64}{1.38} & 27.56 & 43.6 \\
\hsa{} & 58.73 & 49.71 & \pmv{63.77}{0.83} & \pmv{56.84}{0.59} & 35.26 & 42.4 \\
UWT-Net & 58.02 & 51.56 & \pmvb{64.92}{0.47} & \pmvb{59.08}{0.62} & 29.74 & 62.0 \\
\midrule
UNet-R50 (IN-1K)$^\dagger$ & 65.18 & 59.04 & \pmvb{66.67}{0.59} & \pmvb{59.45}{1.27} & 25.38 & 66.5 \\
\bottomrule
\end{tabular}}
\end{table}

\begin{table}[t]
\centering
\caption{FP32 inference on an RTX~3090 (150 runs, batch 1, $256^2$). We count two FLOPs per MAC and exclude auxiliary heads. GFLOPs are profiler estimates. MB denotes peak memory.}
\label{tab:eff}
\setlength{\tabcolsep}{4.6pt}
\renewcommand{\arraystretch}{1.04}
\resizebox{\columnwidth}{!}{%
\begin{tabular}{lcccc}
\toprule
\textbf{Method} & Params (M) $\downarrow$ & GFLOPs $\downarrow$ & FPS $\uparrow$ & MB $\downarrow$ \\
\midrule
SUIM-Net (RSB) & 4.21 & 65.57 & 105.36 & 138.4 \\
Mobile U-ViT-L & 6.21 & 20.89 & 81.48 & 108.5 \\
CNM-UNet & 9.65 & 29.79 & 91.75 & 94.4 \\
SegFormer-B2 & 27.35 & 28.39 & 58.55 & 224.1 \\
DeepLabV3-R50 & 39.64 & 82.06 & 80.08 & 237.7 \\
\midrule
\underline{UWT-Net} & \underline{29.54} & \underline{64.95} & \underline{85.06} & \underline{263.5} \\
\textbf{UWT-Net + AquaPrior} & \textbf{29.74} & \textbf{66.58} & \textbf{61.96} & \textbf{303.8} \\
\underline{\hsa{}} & \underline{35.06} & \underline{71.87} & \underline{55.21} & \underline{295.2} \\
\textbf{\hsa{} + AquaPrior} & \textbf{35.26} & \textbf{73.51} & \textbf{42.37} & \textbf{338.7} \\
\bottomrule
\end{tabular}%
}
\end{table}

\textbf{Cross-backbone results.}
With the same module settings, AquaPrior improves both mIoU and BF1 on all four backbones in \Cref{tab:transfer}.
Among from-scratch models, UWT-Net gains 6.90\,pp mIoU and 7.52\,pp BF1 (reaching 64.92\% and 59.08\%), and SegFormer-B2 gains 3.01 and 2.90\,pp.
On an ImageNet-pretrained ResNet-50 U-Net (65.18\% base mIoU), AquaPrior still raises mIoU by 1.49\,pp (all three runs) and BF1 by 0.41\,pp with 0.54\% extra parameters (25.24\,M to 25.38\,M) at 66.5\,FPS.

\textbf{Inference cost.}
On \hsa{}, UPG and four PGDR blocks add 7,128 and 187,844 parameters, respectively (194,972 total, 0.56\%).
Latency rises from 18.11 to 23.60\,ms (30.3\%) and peak memory by 43.5\,MB (\Cref{tab:eff}); \texttt{thop} reports 1.64 additional GFLOPs, excluding $\approx$0.82 GFLOPs for $QK^\top$ and $AV$.
On UWT-Net, latency rises from 11.76 to 16.14\,ms (37.2\%, 62.0\,FPS), driven mainly by memory-bandwidth-bound full-resolution UPG and multi-stage attention reductions.

\begin{table}[t]
\centering
\caption{Ablation studies on the SUIM test set (\%). Entries with $\pm$ report means and population SDs over three random runs; $^\ddagger$ denotes single-run (seed 2026) controls. DS denotes deep supervision.}
\label{tab:ablation}
\setlength{\tabcolsep}{2.6pt}
\renewcommand{\arraystretch}{1.03}
\resizebox{\columnwidth}{!}{%
\begin{tabular}{@{}lccc@{}}
\toprule
\textbf{Prior \& supervision (\hsa{})} & mIoU & Dice & BF1 \\
\midrule
\hsa{} backbone (35.06\,M) & \pmv{58.73}{0.96} & \pmv{71.36}{0.64} & \pmv{49.71}{1.46} \\
\hsa{} + DS (35.06\,M) & \pmv{61.00}{1.77} & \pmv{72.87}{1.37} & \pmv{53.42}{0.80} \\
UPG residuals only & \pmv{61.66}{3.18} & \pmv{73.37}{2.28} & \pmv{54.89}{3.52} \\
Independent stage priors (35.26\,M) & \pmv{61.99}{1.37} & \pmv{73.62}{0.84} & \pmv{55.45}{1.32} \\
Shared prior, single proj.\ (35.25\,M) & \pmv{62.77}{0.45} & \pmv{74.39}{0.95} & \pmv{56.77}{0.93} \\
No prior (PGDR + DS only, 35.25\,M) & \pmv{62.99}{1.68} & \pmv{73.97}{1.30} & \pmvb{57.10}{1.43} \\
No DS (UPG + PGDR only, 35.26\,M) & \pmv{63.10}{0.92} & \pmv{74.27}{0.55} & \pmv{55.86}{0.21} \\
\textbf{\hsa{} + AquaPrior (35.26\,M)} & \pmvb{63.77}{0.83} & \pmvb{74.74}{0.50} & \pmv{56.84}{0.59} \\
\midrule
\multicolumn{4}{@{}l}{\textbf{Prior on UWT-Net (3-run test)}}\\
\midrule
UWT-Net + PGDR + DS (no prior) & \pmv{63.89}{0.31} & \pmv{74.79}{0.22} & \pmv{57.16}{0.64} \\
\textbf{UWT-Net + AquaPrior} & \pmvb{64.92}{0.47} & \pmvb{75.51}{0.37} & \pmvb{59.08}{0.62} \\
\midrule
\multicolumn{4}{@{}l}{\textbf{Input cues \& PGDR components (\hsa{})}}\\
\midrule
Raw RGB stem ($\mathbf I$ only) & \pmv{61.71}{3.27} & \pmv{73.42}{2.45} & \pmv{54.98}{2.81} \\
Local contrast $\mathbf I_{\rm hf}$ only & \pmv{63.60}{1.16} & \pmv{74.79}{0.71} & \pmvb{58.10}{0.54} \\
Color transform $\widetilde{\mathbf I}$ only & \pmvb{64.62}{1.21} & \pmvb{75.29}{0.82} & \pmv{56.98}{1.69} \\
Uniform head weights (no entropy) & \pmv{64.16}{0.50} & \pmv{74.78}{0.27} & \pmv{57.32}{0.14} \\
No local path$^\ddagger$ / No global path$^\ddagger$ & 63.06 / 62.80 & 75.25 / 74.53 & 54.30 / 54.43 \\
\bottomrule
\end{tabular}}
\end{table}

\subsection{Ablation studies}
\label{sec:ablation}

\textbf{Prior design and deep supervision.}
On \hsa{} (\Cref{tab:ablation}), deep supervision alone (\hsa{} + DS) raises SUIM test mIoU to 61.00\% and BF1 to 53.42\%, whereas \hsa{} + AquaPrior without DS already reaches 63.10\% mIoU and 55.86\% BF1 (+4.37/+6.15\,pp over the backbone), confirming that UPG and PGDR drive the main gains.
Relative to PGDR + DS alone (62.99\% mIoU, 57.10\% BF1), adding the shared prior on \hsa{} adds 0.78\,pp mIoU and halves SD (1.68 to 0.83\,pp), while BF1 is already captured by PGDR + DS ($-0.26$\,pp).
On UWT-Net, adding the shared prior over PGDR + DS improves all three runs (+1.03\,pp mIoU to 64.92\%, +1.92\,pp BF1 to 59.08\%).
On \hsa{}, the shared prior also beats independent downsampled priors by 1.78\,pp mIoU and 1.39\,pp BF1, and stage-specific $V_k$ beats a single projection by 1.00\,pp mIoU.

\textbf{Input cues.}
Calibrated RGB alone peaks in mIoU (64.62\%) and Dice (75.29\%), whereas local contrast alone peaks in BF1 (58.10\%).
On SUIM test images, $\widetilde{\mathbf I}$ has ${\approx}10\times$ larger RMS than interior $\mathbf I_{\rm hf}$ (0.369 vs.\ 0.037), and zero padding in \Cref{eq:hf} raises the 3-pixel border RMS to 0.123 (\Cref{fig:prior}); direct concatenation thus trades peak single-metric scores for lower mIoU SD (0.83\,pp).

\textbf{PGDR components.}
Entropy routing improves validation mIoU by 0.36\,pp (61.07\% vs.\ 60.71\%), but on SUIM test uniform head weights score slightly higher (64.16\% mIoU, 57.32\% BF1), indicating no net test-set advantage over uniform aggregation.
Removing either the local or global path lowers single-run test BF1 by 2.54 or 2.41\,pp (54.30\% and 54.43\%) and mIoU to 63.06\% or 62.80\%, confirming that both branches aid boundary refinement.

\subsection{Scope and limitations}
Our main benchmark trains from scratch at $256\times256$; while \Cref{tab:transfer} confirms gains on pretrained ResNet-50 U-Net, higher resolutions and recent underwater pretrained decoders remain untested.
USIS10K measures agreement with salient masks, so predictions on unlabeled objects count as errors (\Cref{fig:qual}, row four).
Embedded latency and power remain untested.

\section{Conclusion}
AquaPrior learns a shared full-resolution underwater prior from global color statistics and local contrast using only segmentation masks, and adapts it via stage-specific projections to guide local filtering and global attention.
It improves mIoU and BF1 on SUIM across \hsa{}, UWT-Net, SegFormer-B2 and ImageNet-pretrained ResNet-50 U-Net, and on projected USIS10K for \hsa{}.
Ablations confirm that gains persist without deep supervision, stage-specific projections outperform a shared projection (+1.00\,pp mIoU on \hsa{}), and the shared prior over PGDR + DS adds 1.03\,pp mIoU and 1.92\,pp BF1 on UWT-Net.

\linespread{0.975}
\bibliographystyle{IEEEtran}
\bibliography{refs}
\end{document}